\documentclass[twocolumn]{article}

\usepackage{setting}

\SetTitleLeft{An Open-Source Framework for Early-Stage Warehouse Planning of Mobile Robot Fleets}
\SetHeaderAuthor{Franke et al.} 

\begin{document}

\begin{TitlePage}

\FullTitle{An Open-Source Framework for Early-Stage Warehouse Planning of Mobile Robot Fleets}

\Authors{
    \textit{Sven Franke$^{1,*}$, Dennis Daniel Kania$^{1}$, Cem Güney Öztekin$^{1}$, \\ Christopher Reining$^{1,2}$, and Alice Kirchheim$^{1,2}$}\\
    $^{1}$Department of Mechanical Engineering, TU Dortmund University, Dortmund, Germany \\
    $^{2}$Fraunhofer Institute for Material Flow and Logistics IML, Dortmund, Germany \\
    *Correspondence: sven.franke@tu-dortmund.de


}

\begin{Abstr}
\textbf{Purpose} -- 
Early-stage planning of mobile robot fleets is difficult for organizations lacking specialist knowledge and access to proprietary, possibly vendor-specific, planning software. 
The idea of open-source software potentially reduces these barriers. 
Yet, no open framework supports the early evaluation of warehouse fleet concepts. This study develops such a framework and derives the requirements it should satisfy.

\textbf{Design/method/approach} --
Following the design science research approach, shortcomings of existing planning approaches and open-source robotics frameworks are translated into a design checklist. 
The resulting artifact integrates fleet management, standardized robot communication, message exchange, environment representation and three-dimensional visualization. 
It is instantiated with six mobile robots and nine transport relations and evaluated through functional verification, an exploratory survey ($n=12$) and expert face validation ($n=5$).

\textbf{Findings} -- 
The framework offers a modular workflow for connecting open-source components and examining mobile robot concepts before procurement or implementation. 
All predefined orders completed their pickup-and-delivery sequence. 
No communication or connection errors were observed when processing the required messages.
Experts perceived the framework and accompanying guideline as suitable for early-stage planning, particularly for organizations with limited prior experience. 

\textbf{Originality/value} -- 
To the authors’ knowledge, this is the first openly available framework connecting vendor-independent fleet management, standardized robot communication and warehouse visualization specifically for early-stage planning. 
It combines a reusable architecture, requirements checklist, reproducible instantiation and empirical evidence of perceived utility.
The modular structure also supports transfer to other industrial scenarios.
\end{Abstr}


\begin{PaperType}
    Research paper
\end{PaperType}

\end{TitlePage}


\section{Introduction}\label{sec:introduction} 
Mobile robots (MRs) have become an important element of warehouse automation because they enable flexible material flows in increasingly dynamic and interconnected operations \cite{ifr2025worldrobotics,fragapane2021planning}. 
Their planning begins well before a specific robot or supplier is selected. 
Early-stage warehouse planning denotes the exploratory phase in which alternative layouts, transport processes, fleet configurations, control concepts, and system interfaces are assessed before detailed design and procurement decisions are fixed. 
These decisions are strongly interdependent and therefore difficult to evaluate without specialized knowledge and suitable software. 
In practice, the planning and integration of MR fleets frequently depend on expert support and vendor-specific software ecosystems, creating a particular barrier for small and medium-sized enterprises with limited resources and experience \cite{franke2023identification,grooss2022surround}. 
Open-source software offers a potential way to reduce this dependency by making system components inspectable, reusable, and adaptable \cite{fortunato2021case,barba2022defining}.
Research provides extensive methods for fleet sizing, routing, task allocation, traffic control and detailed warehouse analysis \cite{fragapane2021planning,lienert2018simulation,piqueiro2025simulation}. 
Open-source robotic frameworks provide reusable middleware, vehicle software, fleet coordination and virtual environments \cite{quigley2009ros,macenski2022ros2,sikand2021robofleet,valner2022scalable}. 
These contributions solve important development and operational problems, but they do not constitute an out-of-the-box pathway for early warehouse planning. 
A planner must still combine demand data, a transport topology, fleet management, robot communication and an interpretable warehouse representation. 
Existing planning case studies are often too specific to a given use case, technically demanding or dependent on proprietary tools, whereas open robotics frameworks generally assume that an architecture and integration expertise already exist. 
The gap is therefore not a lack of algorithms or software components, but the absence of a coherent open workflow that turns limited warehouse information into an observable fleet concept.
\clearpage
This study addresses that gap through design science research (DSR) \cite{hevner2004design,peffers2007design}. 
Literature on MR fleet planning and open-source software is first translated into a checklist for the deployment of open-source frameworks. 
The checklist guides a modular framework that connects transport orders, fleet management, standardized MR communication, virtual vehicle execution and a warehouse visualization. 
A step-by-step guideline accompanies the framework. 
All modules are open and inspectable. 

The goal of this study is to develop an open-source framework that enables users without prior expertise to conduct early-stage planning of MR fleets. 
To the best of the authors’ knowledge, it is the first software framework which can be deployed solely relying on open-source components to allow for early-stage warehouse planning for and by everyone. 
This contribution is complemented by usability-related evidence from expert face validation.

The remainder of this paper is structured as follows. Section~\ref{sec:RelatedWork} reviews warehouse planning, open-source frameworks, standardized interfaces, and concludes with the checklist for deploying open-source frameworks. Section~\ref{sec:Method} presents the DSR process and validation approach. Section~\ref{sec:Results} presents the framework, warehouse use case, and validation results.
Section~\ref{sec:discussion} discusses the findings and their transfer to other scenarios.
Section~\ref{sec:Conclusion} concludes the paper.

\section{Background and Related Work}\label{sec:RelatedWork}

This section introduces MR fleets and the decisions involved in their early-stage planning first. 
It then reviews open-source software for robot development, simulation, and fleet operation, identifies limitations of existing planning support, and derives a checklist for the deployment of an open-source planning framework. 
The resulting gap motivates the usability-oriented evaluation conducted in this study.

\subsection{Mobile Robot Fleets in Warehouse Planning}\label{subsec:mr_fleets}
An MR fleet consists of several mobile vehicles whose tasks, movements and shared resources must be coordinated at system level \cite{morais2025review}. 
Individual vehicles may differ in navigation method and autonomy, but a warehouse fleet additionally requires transport requests, assignment decisions, traffic coordination, charging or parking rules and interfaces to stations and higher-level systems. 
Typical applications include point-to-point transport, replenishment, goods-to-person supply, pallet movement and connections between manual and automated process areas \cite{fragapane2021planning,fragapane2024autonomous}. 
The performance and practicality of the whole system can therefore not be inferred from the specification of one robot alone \cite{franke2026automated}.

Early-stage planning denotes the phase in which the principal system concept is explored before vendors, detailed layouts, control rules, and equipment configurations have been fixed. 
Planners must estimate the required fleet size, define transport relations and handover points, compare layouts, select robot capabilities, and determine how orders, traffic, charging, and peripheral interactions should be handled. 
These choices are interdependent: adding robots may increase capacity but can also cause congestion. 
A shorter route may create contention at a station and dispatching or charging policies can alter the fleet size required to meet a throughput target \cite{fragapane2021planning,lienert2018simulation}. 
Consequently, isolated sizing formulas provide only limited support once demand and interaction effects become relevant.

Discrete-event material flow simulation can make these dependencies observable before physical implementation. 
Simulation allows planners to address fleet configurations, and control policies and compare outcomes such as throughput, utilization, waiting time, travel time, and congestion. 
However, a useful planning environment must represent not only robot motion but also transport demand, fleet decisions, interfaces, and warehouse processes. 
Existing studies frequently build scenario-specific models for answering a particular sizing, routing, or control question \cite{agalianos2020discrete,piqueiro2025simulation}. 
Although such studies demonstrate the value of simulation, their models and integration logic are often difficult to reuse outside the investigated case. 
Early-stage planning therefore requires an accessible system-level workflow, not merely an isolated simulator or optimization algorithm.

\subsection{Requirements of Open-Source Frameworks and Shortcomings of Existing Planning Support}\label{subsec:oss_frameworks}

Open-source software (OSS) can lower barriers to early planning because source code, configurations, and dependencies can be inspected and adapted while vendor commitments remain low. 
The checklist in Table~\ref{tab:oss_framework_checklist} translates the reviewed literature into requirements for this specific purpose. 
It combines established OSS adoption and quality concerns \cite{adewumi2016quality,li2022selection,yilmaz2024quality} with requirements specific to MR fleets and warehouse planning. 
C1 and C4 concern scenario representation and decision support, C2 and C3 address modularity, extensibility, and interoperability. 
C5--C7 cover usability, reproducibility, and software quality, and C8 requires evaluation aligned with the framework's intended purpose and users.

\begin{table*}[t]
\centering
\caption{Checklist for an open-source framework for early-stage MR fleet planning (Authors own work).}
\label{tab:oss_framework_checklist}
\small
\renewcommand{\arraystretch}{1.12}
\begin{tabular}{p{0.045\textwidth} p{0.17\textwidth} p{0.29\textwidth} p{0.39\textwidth}}
\hline
\textbf{ID} & \textbf{Requirement} & \textbf{Explanation} & \textbf{Operational meaning for this use case} \\
\hline
C1 & Scenario coverage & The framework represents the entities, decisions, inputs, and processes required for its intended application domain. & It represents warehouse layout, stations, transport demand, fleet configurations, control choices, parking positions, and relevant material-flow processes. \\
C2 & Modularity and extensibility & The framework separates functions into components that can be replaced or extended through explicit interfaces. & Order input, fleet management, communication, MR execution, and warehouse representation are separated so that robots, policies, and connected tools can be exchanged or extended. \\
C3 & System interoperability & Independent systems can exchange and correctly interpret information across technological and vendor boundaries. & Standardized, message-based interfaces connect MRs and fleet management, accept transport demand originating at WMS/ERP level, and provide extension points for peripherals and heterogeneous equipment. \\
C4 & Decision support & The framework provides observable or measurable outputs that enable alternatives to be compared and planning decisions to be justified. & Assignments, routes, resource reservations, order states, vehicle states, and completed transport relations can be observed when layouts, transport relations, or fleet configurations are changed. \\
C5 & Usability and guidance & Intended users can install, configure, operate, and interpret the framework with manageable effort and adequate support. & A step-by-step workflow explains scenario configuration, component start-up, execution, observation, and troubleshooting for early-stage MR fleet planning. \\
C6 & Reproducibility & Independent users can recreate the framework and obtain traceable results using disclosed materials and assumptions. & The integration code, configurations, warehouse scenario, order definitions, assumptions, dependencies, software versions, and execution procedure are made available. \\
C7 & Software quality & The software is maintainable, tested, reliable within its intended scope, and governed by transparent licenses. & Clearly separated components, documented dependencies and licenses, and functional tests of order execution and message exchange support reliable reuse of the planning framework. \\
C8 & Purpose-aligned empirical evaluation & The evaluation methods, participants, and evidence correspond to the framework's intended purpose and stated claims. & Functional verification assesses the complete planning path, while the relevance survey and expert face validation examine comprehensibility, usefulness, and suitability for early-stage planning. \\
\hline
\end{tabular}
\end{table*}

Open development supports reproducibility and reuse across research and industrial projects \cite{fortunato2021case,barba2022defining,prlic2012open}. 
These benefits are not granted by default.
Documentation, licensing, maintainability, compatibility, project activity, and integration effort determine whether an open component is practically usable \cite{sanchez2020open,hauge2010adoption,stol2010challenges,li2022selection}. 
In particular, source availability does not compensate for fragmented installation and configuration processes, a well-known OSS usability challenge \cite{nichols2003usability,raza2012osumm}. 
Openness must therefore be supported by guidance, reproducibility, and software quality as captured by C5--C7.

The robotics community provides mature open components that address individual requirements. 
ROS and ROS\,2 offer communication mechanisms, packages, and development tools for distributed robot applications, supporting modularity and interoperability \cite{quigley2009ros,macenski2022ros2}. 
ARGoS, Gazebo, Webots, and CoppeliaSim provide virtual robot environments with different trade-offs between physical fidelity, scale, and integration effort \cite{pinciroli2012argos,pitonakova2018comparison,farley2022simulator}. 
Such environments can contribute to scenario representation and observable behavior. 
Installing one of them, however, does not define warehouse transport demand, configure a fleet manager, or establish a guided planning sequence. 
They are development tools from which planning support can be constructed.
Open solutions also operate at fleet level. 
RoboFleet focuses on communication and management for distributed robot fleets \cite{sikand2021robofleet}, while Open-RMF coordinates heterogeneous fleets and shared infrastructure across different application domains \cite{valner2022scalable}. FORMIGA supports modular fleet-management research, and openTCS provides configurable transport-order processing, routing, and traffic coordination \cite{yalcinkaya2026formiga,gebser2018routing}. 
These systems address important aspects of C2--C4. 
The reviewed contributions, however, do not package a continuous workflow that starts with basic warehouse assumptions, configures orders and topology, connects fleet management with virtual MRs, exposes the resulting material flow, and guides an inexperienced planner through the process.
Warehouse-planning research addresses complementary decisions such as fleet sizing, routing, dispatching, layout, and control policies \cite{fragapane2021planning,de2022decentral,agalianos2020discrete}. 
These studies provide greater analytical depth than the present work, but frequently require detailed input data, specialist knowledge, proprietary software, or case-specific implementation logic. 
Consequently, neither existing planning research nor open robotics software alone provides a low-threshold and reproducible pathway from incomplete warehouse assumptions to inspectable planning alternatives. 
The relevant design problem is therefore to organize established components around the information and decisions available during early-stage planning while satisfying the requirements summarized below.
Within the reviewed peer-reviewed literature, no contribution combines all of these elements into a coherent, implementation-oriented workflow for early-stage warehouse planning by users without specialist robotics integration expertise. 
Available frameworks provide valuable subsystems, and simulation studies provide planning methods, but the connection between them remains case-specific. 

\section{Method}\label{sec:Method}
This study uses DSR to create and evaluate an artifact for early-stage warehouse planning. 
The artifact consists of a reference framework, an executable warehouse instantiation and an implementation guideline. 
DSR is appropriate because the research goal concerns how existing open components should be selected, bounded and connected to solve a practical planning problem, rather than whether one routing or assignment algorithm outperforms another \cite{hevner2004design,peffers2007design}.

\subsection{Design Science Research Approach}\label{subsec:dsr}
The procedure follows the six activities proposed by \cite{peffers2007design}. 
First, \emph{problem identification and motivation} combined the literature review with an exploratory relevance survey. 
The problem was specified as the missing pathway between limited warehouse information and an inspectable MR fleet concept. 
Second, the \emph{objectives of a solution} were expressed through criteria in Table~\ref{tab:oss_framework_checklist}. 
This step fixed the intended scope: accessible concept development and functional plausibility checking, not detailed dimensioning or optimization.
Third, \emph{design and development} translated the checklist into the framework for planning input, fleet management, communication, MR behavior and warehouse representation. 
Existing open components were selected for these responsibilities, while the authors developed the connecting configurations, scenario files and procedural guidance. 
Fourth, \emph{demonstration} instantiated the framework in one warehouse case. 
The scenario was intentionally simple enough for its planning logic to remain visible: three pickup stations were connected to three delivery stations by a fleet of six MRs.
Fifth, \emph{evaluation} combined a functional verification with two formative assessments of problem relevance and perceived utility. 
This combination follows the DSR principle that an early artifact should be tested both against its designed function and against the context in which it is intended to create value \cite{venable2016feds}. 
Sixth, \emph{communication} is realized through the framework, the warehouse case and the supplementing implementation guideline. 
The resulting chain from problem to criteria, artifact and evidence is maintained throughout Sections~\ref{sec:Results} and \ref{sec:discussion}.

\subsection{Evaluation Design}\label{subsec:validation}
The functional verification examined whether the configured planning assumptions formed a complete executable process. 
A fixed batch contained one order for every combination of the three incoming-goods and three outgoing-goods stations, resulting in nine transport orders. 
A run was considered successful if all orders were generated and assigned, every MR completed the required pickup and delivery actions and the order reached its completed state, the order and state messages required by the workflow were processed without reported communication or connection errors, and fleet coordination released shared routes and returned the vehicles to their configured parking positions. 
Component status views and the retained order history were used for observation. 
The verification was designed as a feasibility check, not as a reliability, throughput or scalability benchmark.

An exploratory relevance survey supported problem identification. 
It comprised 12 academic respondents with different levels of experience in warehouse and MR systems. 
Six statements addressed the expertise required for early planning, difficulty without external support, accessibility of existing tools and the need for transparent, reproducible and vendor-independent support. 
Responses used a five-point Likert scale from strongly disagree to strongly agree \cite{likert1932technique}.

The completed artifact and guideline were then subjected to expert-based face validation. 
Five industry practitioners experienced in warehouse or MR systems participated in a structured pre- and post-assessment. 
The pre-assessment captured their view of independent early planning, awareness of vendor-independent solution paths and perceived relevance of open interfaces. 
Participants then received a guided walkthrough of the planning sequence: defining the warehouse topology and transport relations, starting the connected components, observing orders and vehicle states, and using the implementation guideline. 
The post-assessment addressed perceived suitability, awareness and practical relevance. An open question collected limitations and suggestions.
 
Medians are the primary summaries, means and standard deviations support comparison with the original five-point items. 
The small samples do not support inferential or representative claims. 
Moreover, face validation after a walkthrough measures perceived comprehensibility and suitability, not whether inexperienced users can independently install and operate the artifact. 
It is therefore treated as preliminary usability-related evidence rather than a conclusive usability study.

\section{Results}\label{sec:Results}
The DSR process produced three connected results: the reference framework, its warehouse instantiation and the implementation guideline. 
This section first explains how a planner moves from basic assumptions to observable fleet behavior. 
It then reports the functional verification, maps the artifact to the checklist and presents the two empirical assessments.

\subsection{Reference Framework and Planning Flow}\label{subsec:framework_results}
\begin{figure}[htbp]
\centering
\includegraphics[width=\linewidth]{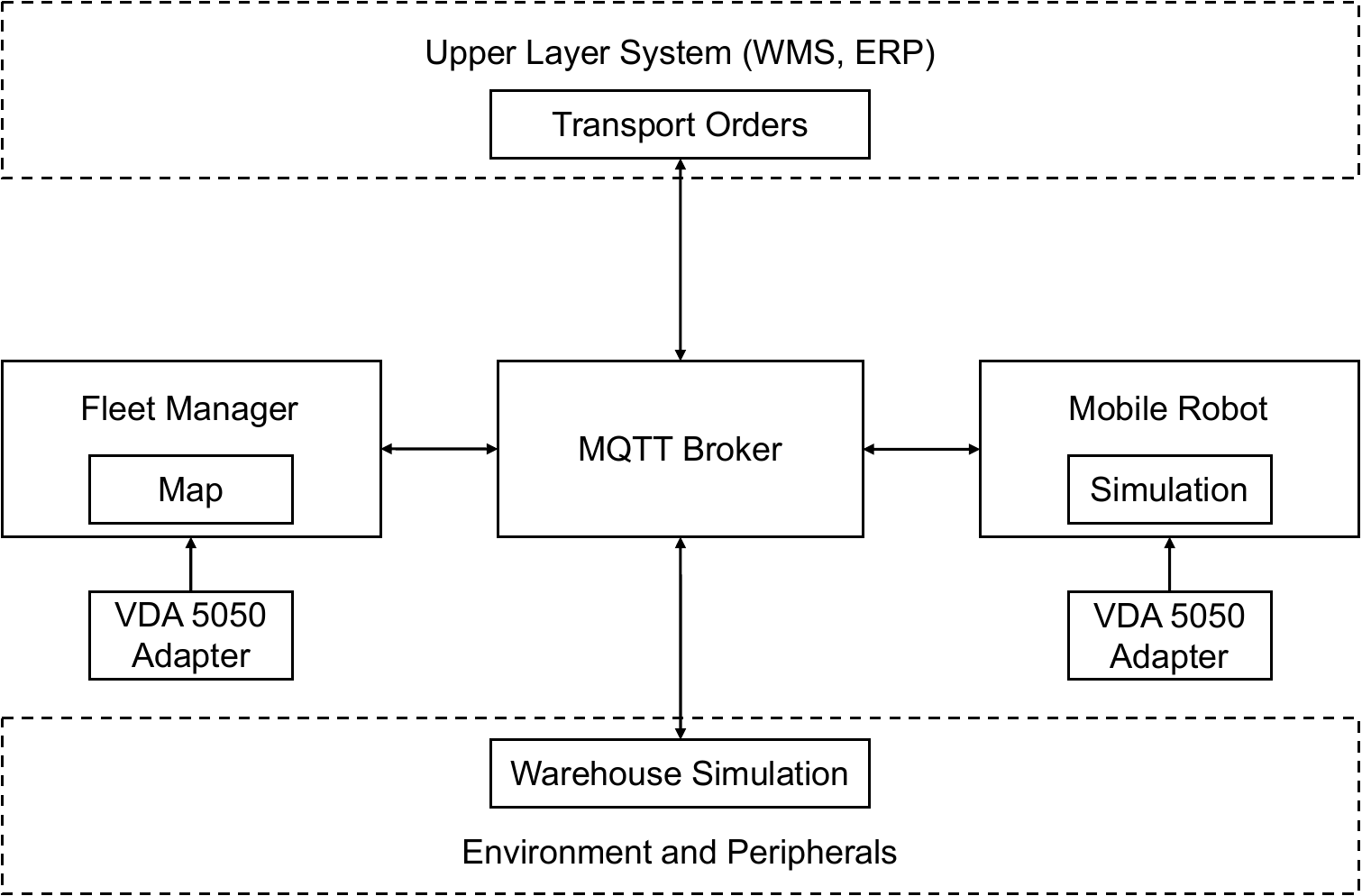}
\caption{Reference framework connecting planning input, fleet management, standardized MR communication and the warehouse representation (Authors own work).}
\label{fig:framework}
\end{figure}

Figure~\ref{fig:framework} shows the reference framework. 
The upper layer represents the information that shall be available during concept development: transport origins and destinations, order relations and an initial fleet configuration. 
The fleet manager transforms these inputs into vehicle assignments and routes and coordinates access to shared topology resources. 
Message-based transport protocols connect the fleet manager to virtual or physical MRs. 
A warehouse representation makes vehicle positions, loads, stations and surrounding process areas understandable in their spatial context. 
The framework defines these responsibilities and their information flow without prescribing one permanent product for each layer.
\clearpage

For a planner, the workflow is intentionally direct. 
First, the transport topology, stations and parking positions are drawn. 
Second, expected origin--destination relations are entered as orders and an initial number of vehicles is selected. 
Third, the connected environment executes these assumptions and exposes assignments, routes, vehicle states and load movements. 
Fourth, the planner changes a layout, order relation or fleet configuration and observes whether the concept remains coherent. 
This cycle provides visual and functional feedback while avoiding a premature commitment to a vendor or detailed process model.

The reference data flow supports progressive replacement. 
A simple order file can later be replaced by a warehouse management system, virtual vehicles can be replaced by physical MRs, and the visual client can be exchanged without changing the responsibility of the other layers. 
VDA\,5050 provides the MR-side communication structure. 
A peripheral interface such as the open-source communication protocol M2X can be attached at the defined environment boundary when doors, stations or other equipment become relevant, but this extension is not required for the basic planning use case \cite{franke2026m2x}.

The open-source claim applies to the framework, its planning and communication core, the integration code, configurations and documentation. 
The instantiated three-dimensional view uses Unity. 
Orders can be configured, assigned, executed and inspected without it, and another visual client can consume the same state information. 
The framework is consequently not locked to Unity, although reproducing the particular scene shown in this paper requires the Unity editor.

\subsection{Warehouse Instantiation}\label{subsec:implementation_results}
The warehouse case comprises six MRs, three incoming-goods stations, three outgoing-goods stations and six parking positions. 
The nine transport relations cover all combinations of pickup and delivery stations. 
An XML file provides the initial orders. 
openTCS represents the topology, assigns orders, calculates routes and coordinates the fleet. 
Its VDA\,5050 adapter exchanges messages through the Mosquitto MQTT broker with virtual MRs based on the open Coaty VDA~5050 library. 
The optional Unity client receives position information and represents MR movements, load pickup and delivery in a warehouse scene.

\begin{figure*}[htbp]
\centering
\includegraphics[width=0.9\linewidth]{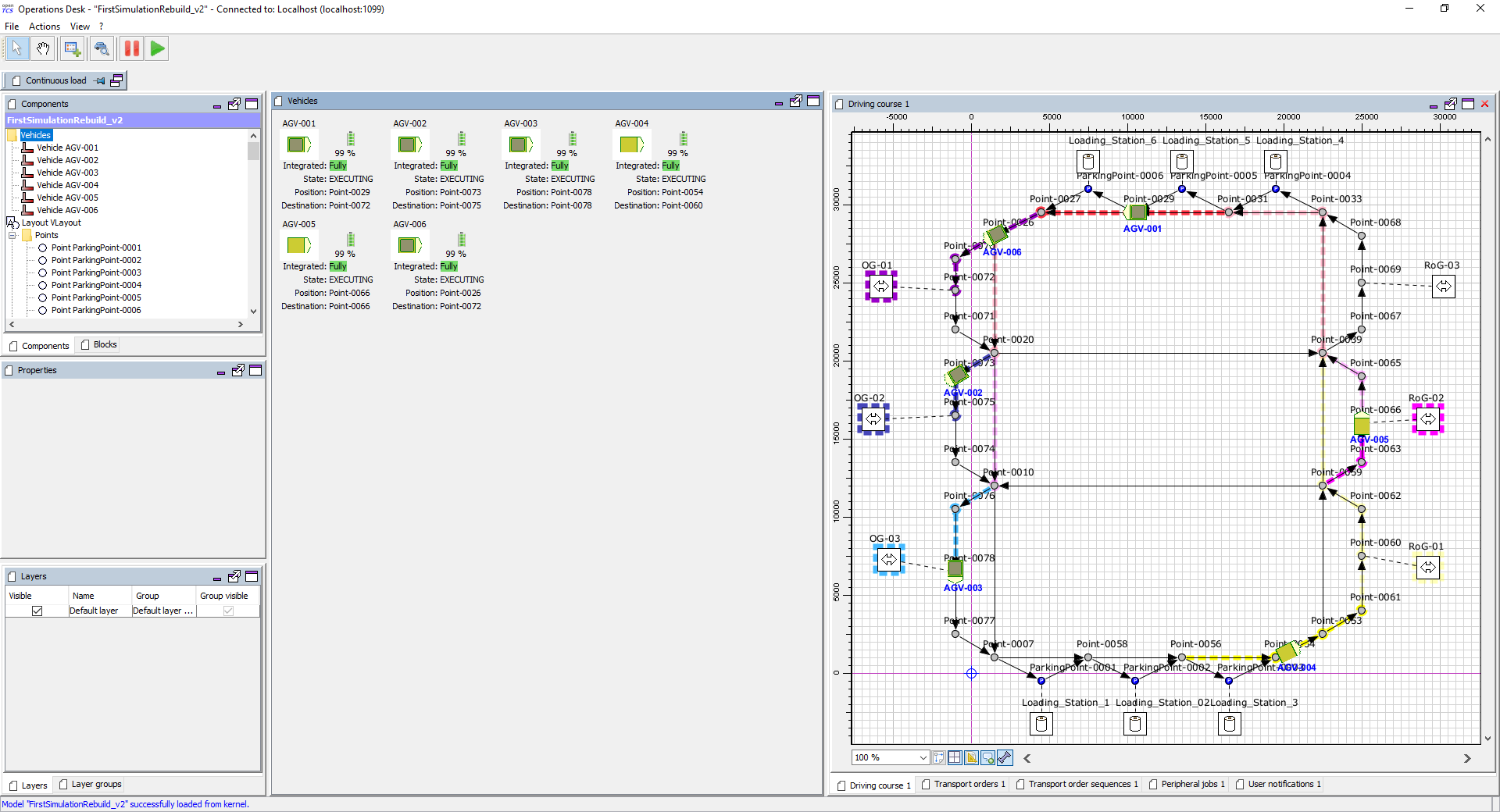}
\caption{Planning and operational view of the warehouse case with six MRs, stations, parking positions and active routes (Authors own work, screenshot openTCS).}
\label{fig:opentcs}
\end{figure*}

Figure~\ref{fig:opentcs} presents the planning and operational view. 
The MR list exposes integration state, activity, current position and destination. 
The topology shows stations, parking positions, assigned routes and resource reservations. This view is sufficient to inspect whether the configured planning logic is being executed and where vehicles wait for shared resources.

The instantiated data flow begins when an XML order specifies a pickup and a delivery station. 
OpenTCS assigns the order and converts the route and required actions into VDA\,5050 messages. 
The addressed MR processes these instructions and returns its current state and position. 
OpenTCS updates order progress and fleet coordination, while the optional warehouse view positions the corresponding MR and load. 
The same sequence applies to every order and closes the path from a simple transport relation to observable execution.

\begin{figure}[htbp]
\centering
\includegraphics[width=\linewidth]{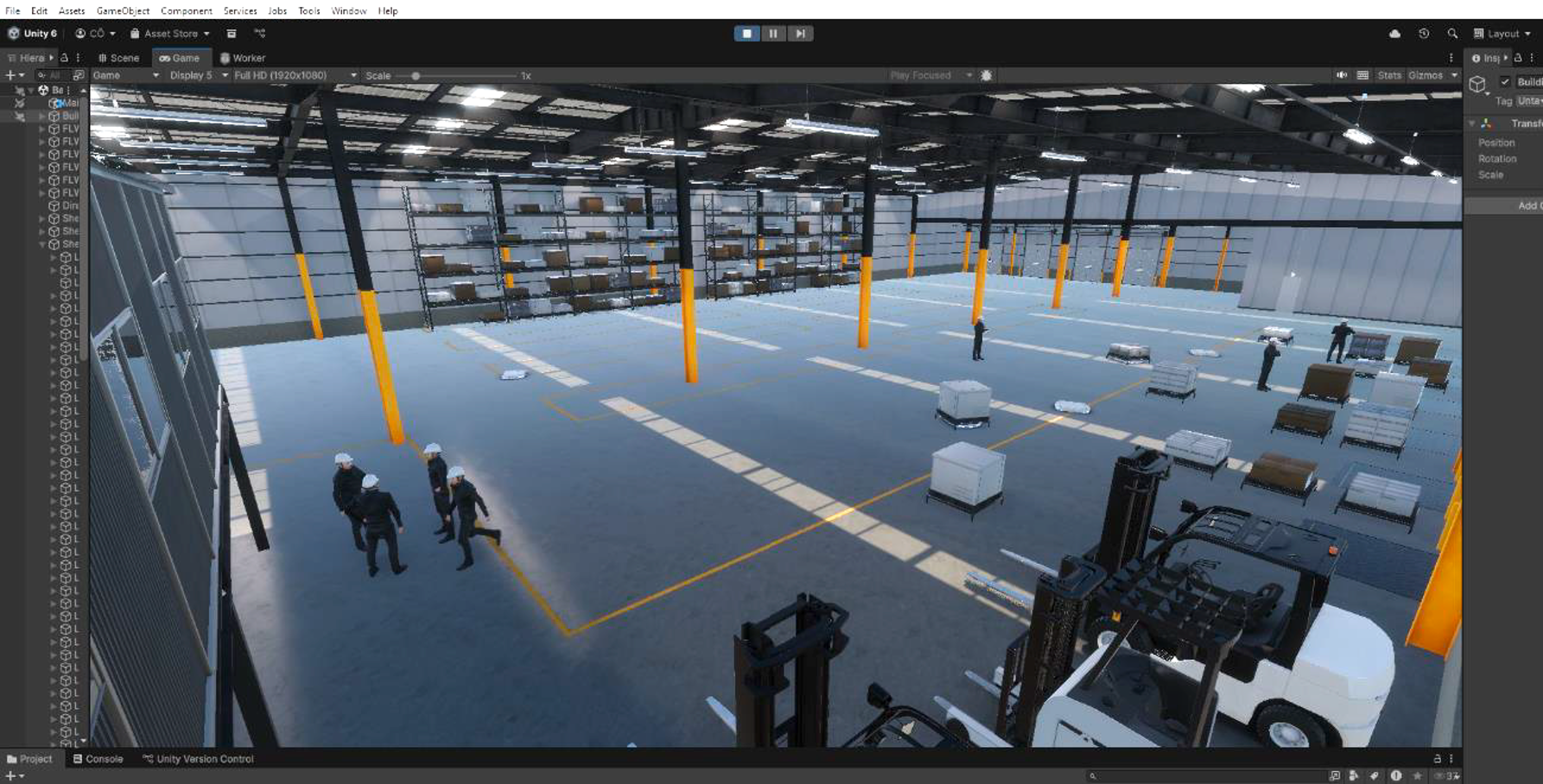}
\caption{Three-dimensional warehouse view used to communicate MR movements and load-handling processes (Authors own work, screenshot Unity).}
\label{fig:unity}
\end{figure}

Figure~\ref{fig:unity} shows the spatial view used during the walkthrough. 
Its purpose is to communicate the concept and reveal obvious spatial inconsistencies, such as unsuitable station placement or unintuitive traffic areas. 
It is not calibrated as a digital twin and does not provide predictive throughput or travel-time accuracy.

All nine orders were assigned and completed. 
Each covered its specified pickup and delivery relation and reached the completed state. 
The required order, state and position messages were processed without observed errors or connection interruptions. 
Shared routes were released as required, and all six MRs returned to their configured parking positions after the batch. 
These results establish that the framework can connect the required planning layers for the investigated case. 
They do not establish long-term reliability or comparative performance.
The complete reproduction procedure is supplied as supplementary material. 
Three testers implemented the guideline and worked together to improve it iteratively.
It documents software versions and dependencies, openTCS and VDA\,5050 configuration, the warehouse map, station attributes, virtual-MR setup, order files, the optional Unity project, the start-up sequence and troubleshooting. 
Moving these operational details to the supplement keeps the article focused on the planning artifact while retaining a traceable path to the executable case.

Table~\ref{tab:checklist_assessment} maps the framework to the checklist for open-source frameworks. 

\begin{table*}[htbp]
\centering
\caption{Assessment of the framework against the use-case-specific checklist (Authors own work).}
\label{tab:checklist_assessment}
\small
\renewcommand{\arraystretch}{1.10}
\begin{tabular}{ p{0.045\textwidth} p{0.18\textwidth} p{0.13\textwidth} p{0.52\textwidth}}
\toprule
\textbf{ID} & \textbf{Requirement} & \textbf{Status} & \textbf{Evidence in the current use case} \\
\midrule
C1 & Scenario coverage & Addressed & The instantiated scenario combines a warehouse topology, three pickup and three delivery stations, six parking positions, nine transport relations, six MRs, fleet-control decisions, and the associated pickup, delivery, and parking processes. \\
C2 & Modularity and extensibility & Addressed & Order input, fleet management, MQTT communication, MR execution, and the optional warehouse view are implemented as separate components with explicit interfaces. This separation permits connected robots, policies, and visualization tools to be replaced or extended. \\
C3 & System interoperability & Addressed & VDA\,5050 and MQTT decouple fleet management from MR execution, while the order input represents demand that could originate from a WMS or ERP system. The framework also provides an extension point for peripheral interfaces. However, productive WMS/ERP integration, peripheral equipment, and heterogeneous physical MRs were not examined. \\
C4 & Decision support & Addressed & Assignments, routes, resource reservations, order states, vehicle states, and material movements remain observable when planning inputs are changed. The framework therefore supports the inspection of alternatives, but no systematic comparison using quantitative planning indicators was conducted. \\
C5 & Usability and guidance & Addressed & The supplementary material provides a continuous workflow for installation, scenario configuration, component start-up, observation, and troubleshooting. \\
C6 & Reproducibility & Addressed & The integration code, configurations, warehouse scenario, order definitions, assumptions, dependencies, software versions, and execution procedure are documented and made available. \\
C7 & Software quality & Addressed & The modular structure, documented dependencies and licenses, and functional verification provide initial evidence of maintainability and reliability. \\
C8 & Purpose-aligned empirical evaluation & Addressed & Functional verification assessed the complete planning path, the relevance survey examined problem relevance, and expert face validation assessed comprehensibility, usefulness, and suitability for early-stage planning. \\
\bottomrule
\end{tabular}
\end{table*}

The mapping shows that the artifact meets the checklist within its deliberately limited planning scope. In particular, it provides the missing orchestration and guidance that individual open components do not deliver by themselves. 

\subsection{Empirical Evaluation}\label{subsec:evaluation_results}
The relevance survey comprised 12 complete responses. Table~\ref{tab:survey_relevance} reports the six items. 
The greatest agreement concerned the need for transparent and reproducible approaches (median $=5.0$, mean $=4.58$) and the expected benefit of a modular, open and vendor-independent guideline and testbed (median $=4.5$, mean $=4.33$). 
Respondents also associated early-stage planning with substantial expertise requirements and difficulty without external support. Perceptions of existing tool availability and awareness of vendor-independent approaches were more heterogeneous.

\begin{table*}[htbp]
\centering
\caption{Exploratory relevance survey ($n=12$ five-point scale from 1 = strongly disagree to 5 = strongly agree) (Authors own work).}
\label{tab:survey_relevance}
\small
\begin{tabular}{p{0.62\textwidth}p{0.085\textwidth}p{0.085\textwidth}p{0.085\textwidth}}
\toprule
\textbf{Item} & \textbf{Median} & \textbf{Mean} & \textbf{SD} \\
\midrule
I am aware of standardized or vendor-independent approaches for integrating mobile robots into warehouse systems. & 3.5 & 3.25 & 1.06 \\
Evaluating the feasibility of mobile robot systems for small and medium-sized enterprises in early planning phases requires substantial expert knowledge. & 4.0 & 4.08 & 0.67 \\
Early-stage decisions for mobile robot systems are difficult to assess without external support. & 4.0 & 4.17 & 0.58 \\
There is a lack of accessible digital tools which is a major barrier to exploring mobile robot-based automation concepts. & 3.5 & 3.67 & 1.23 \\
A guideline for a modular, open, and vendor-independent digital testbed is beneficial for early planning and decision-making, especially for small and medium-sized enterprises. & 4.5 & 4.33 & 0.89 \\
There is a need for reproducible and transparent approaches to support early-stage planning of mobile robot systems. & 5.0 & 4.58 & 0.51 \\
\bottomrule
\end{tabular}
\end{table*}

The survey supports the practical motivation but not the prevalence of the problem in a wider population. 
The mixed ratings for tool availability reinforce the proposed gap: useful tools exist, but their accessibility and integration into one planning sequence remain unclear to potential users.

Five industry practitioners completed the face validation. 
Four reported high and one very high experience with warehouse systems. 
Four reported high and one moderate experience with MRs. 
Table~\ref{tab:survey_experts} summarizes the assessment. 
Before the walkthrough, awareness of concrete vendor-independent planning paths was comparatively low (median $=2.0$, mean $=2.80$). 
After the walkthrough, the experts rated the presented approach as suitable for early-stage planning (median $=4.0$, mean $=4.40$), reported high awareness of a concrete solution path (median $=4.0$, mean $=4.20$) and rated the practical relevance of open and standardized interfaces highly (median $=4.0$, mean $=4.40$).

\begin{table*}[htbp]
\centering
\caption{Expert-based face validation ($n=5$ five-point scale from 1 = strongly disagree to 5 = strongly agree) (Authors own work).}
\label{tab:survey_experts}
\small
\begin{tabular}{p{0.07\textwidth}p{0.53\textwidth}p{0.09\textwidth}p{0.09\textwidth}p{0.09\textwidth}}
\toprule
\textbf{Phase} & \textbf{Item} & \textbf{Median} & \textbf{Mean} & \textbf{SD} \\
\midrule
Pre 1 & Companies, especially SMEs without prior experience, have no possibility to plan and dimension mobile robot systems themselves at an early stage. & 4.0 & 4.00 & 0.71 \\
Pre 2 & I am aware of concrete solutions that enable early-stage evaluation of mobile robot systems without relying on vendor-specific tools or consulting services. & 2.0 & 2.80 & 1.10 \\
Pre 3 & Open and standardized interfaces (e.g., vendor-independent communication standards) are practically relevant for mobile robot system planning. & 4.0 & 3.60 & 0.89 \\
\midrule
Post 1 & The presented approach is suitable for supporting early-stage mobile robot planning in companies and especially SMEs without prior experience. & 4.0 & 4.40 & 0.55 \\
Post 2 & I am now more aware of concrete solutions that enable early-stage evaluation of mobile robot systems without relying on vendor-specific tools or consulting services. & 4.0 & 4.20 & 0.84 \\
Post 3 & Open and standardized interfaces, as used in the presented approach, are practically relevant for mobile robot system planning. & 4.0 & 4.40 & 0.55 \\
\bottomrule
\end{tabular}
\end{table*}

\begin{figure*}[htbp]
\centering
\includegraphics[width=0.9\linewidth]{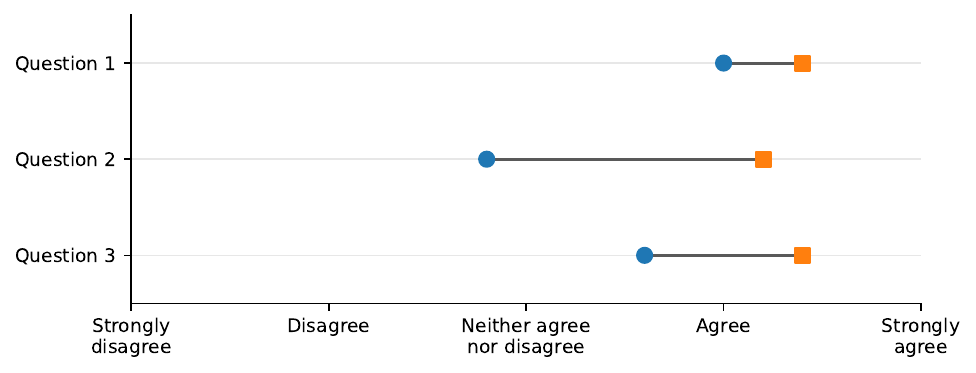}
\caption{Mean ratings for the three aligned pre- and post-assessment themes: independent planning and suitability (Question~1), awareness of vendor-independent solutions (Question~2), and relevance of open interfaces (Question~3). Blue circles indicate pre-assessment items and orange squares post-assessment items (Authors own work).}
\label{fig:expert_comparison}
\end{figure*}

Figure~\ref{fig:expert_comparison} provides a descriptive view of the three related themes. Because the corresponding pre- and post-items are not identically worded, the lines must not be interpreted as paired effect estimates or as an inferential test of change.

The open feedback places the numerical ratings in context. 
Experts viewed the framework mainly as an orientation and communication instrument for the early project phase. 
They emphasized that standardized interfaces create value only when vendors implement them consistently and requested stronger links to higher-level systems and environmental equipment. 
Suggested extensions included automated fleet dimensioning, heterogeneous vehicle types, additional logistics settings and simpler deployment through containerized or browser-based access. Manual setup remained the principal usability concern.

\section{Discussion}\label{sec:discussion}
The main result is not a new fleet-control algorithm or a more detailed vehicle model. 
It is evidence that established open components can be organized around the information available in early warehouse planning. 
The framework turns a small set of assumptions into a visible process that links orders, topology, fleet decisions and material movements. 
This matters because the individual components already existed, yet a potential user still had to determine their roles, interfaces and start-up sequence. 
The checklist and guideline make this integration path explicit.
The functional verification supports this claim at the appropriate level. 
Completing every predefined relation and processing the associated messages without observed errors shows that the layers form a coherent executable planning path. 
It does not show that the selected fleet is optimal, that the environment predicts real throughput or that the components will operate indefinitely without failure. 
The technical evidence should therefore be interpreted as feasibility, not performance validation.
The expert assessment points in the same direction. 
Participants valued the artifact as an orientation and communication instrument and rated its planning suitability positively after the walkthrough. 
Their feedback suggests that early value arises from making a system concept understandable before detailed choices are fixed. 
The framework can expose which stations, order relations, interfaces and responsibilities are required, even when the organization later adopts different products.

Other applications such as ROS\,2, RoboFleet, Open-RMF, FORMIGA and openTCS provide important capabilities for robot software, communication, coordination and fleet operation \cite{macenski2022ros2,sikand2021robofleet,valner2022scalable,yalcinkaya2026formiga,gebser2018routing}. 
The present work neither replaces these systems nor claims superior operational functionality. 
Its contribution precedes their typical deployment focus: it packages planning input, fleet coordination, MR behavior and warehouse representation into a documented concept-development workflow. 
A ROS installation or fleet middleware alone does not provide this workflow out of the box.
Conversely, existing warehouse studies provide more rigorous fleet sizing and policy analysis than the proposed artifact \cite{fragapane2021planning,lienert2018simulation,piqueiro2025simulation}. 
They are indispensable when reliable quantitative decisions are required. 
The proposed framework occupies an earlier position: it helps create a coherent and inspectable concept from which detailed data collection and analysis can proceed. 
It therefore complements rather than competes with optimization and calibrated warehouse models.
The findings also reinforce a central lesson from OSS research. 
Openness is useful only when code is accompanied by clear boundaries, dependencies, configurations and guidance \cite{sanchez2020open,barba2022defining,nichols2003usability}. 
The integration work and procedural documentation are consequently part of the research artifact, not secondary installation details.

One ambiguous finding is that respondents strongly supported transparent planning while rating the lack of available tools less consistently. 
This is compatible with the identified gap: software exists, but it is fragmented and not necessarily recognized as a usable planning path. 
Likewise, high post-assessment ratings coexist with criticism of manual setup. Understanding a guided walkthrough is not equivalent to independent use.
The open-source boundary requires similar precision. 
The framework, core planning functions, adapters, integration artifacts and documentation are open-source. 
The demonstrated Unity view is the only open component, but not truly open-source. 
Treating the view as an interchangeable client makes the framework open and prevents functional lock-in, but the supplied three-dimensional scene still depends on a proprietary editor. 
A future release should add an entirely open visual client to remove this practical qualification.
The technical evidence is limited to one functional run with a virtual fleet, a simplified topology and synthetic orders. 
The case does not include a productive warehouse management system, physical MRs or implemented peripheral equipment. 
It also lacks automated dimensioning, calibrated process times and systematic KPI comparison. 
As the research goal intended, the framework can therefore reveal conceptual inconsistencies and support discussion, but it cannot justify procurement quantities or performance guarantees.
Extensions for a detailed warehouse planning shall be considered in future.
Within these boundaries, the framework can support concept workshops, vendor-neutral requirement discussions, teaching and the preparation of later detailed studies. 
A planner can define basic transport relations, inspect the responsibilities of system components and communicate the resulting fleet concept to operations, IT and suppliers. 
It does not replace safety engineering, detailed layout design, commissioning or contractual performance assessment.
The next development priorities are simpler deployment, automated scenario comparison and direct connections to higher-level systems. 
Heterogeneous and physical MRs should be examined in larger warehouse cases, followed by applications such as production supply, hospitals or service logistics. 

\section{Conclusion} \label{sec:Conclusion}
The decisive test for an open planning framework is not the number of components it connects, but whether planners can use it to turn incomplete assumptions into a shared and inspectable concept. 
This study developed such a framework to support early-stage MR fleet planning without requiring prior specialist knowledge. 
To the best of the authors' knowledge, we are the first to contribute a software for early-stage warehouse planning that solely relies on open-source components, complemented by initial usability-related evidence from expert face validation. 
The authors encourage the community to refine and add new functionalities. 
A joint effort may lead to powerful, yet free to access tools for warehouse planning.

\section*{Declarations}
\begin{itemize}
    \item Conflict of interest: The authors declare no conflict of interest.
\item Funding: No funding was received for this research.
\item Ethics statement: Participation in the survey and interviews was voluntary and anonymous.

\end{itemize}

\bibliographystyle{agsm}
\bibliography{references}
%
\end{document}